%% file: main.tex
\documentclass[conference]{IEEEtran}
\usepackage{times}
\usepackage{amsmath,amssymb}
\usepackage{graphicx}
\usepackage{booktabs}
\usepackage{multirow}
\usepackage[numbers,sort&compress]{natbib}
\usepackage[hidelinks]{hyperref}
\usepackage{float}
\usepackage[capitalize,noabbrev]{cleveref}

\newcommand{\hyp}[1]{\textbf{H#1}}

\hypersetup{
   pdfauthor={Long Ai, Huo Cao, Zhiyuan Qi},
   pdftitle={Intent-Aware Selective Correction for Frozen Vision-Language-Action Policies}
}

\begin{document}

\title{Intent-Aware Selective Correction\\for Frozen Vision-Language-Action Policies}

\author{\authorblockN{Long Ai$^{1}$, Huo Cao$^{2,*}$ and Zhiyuan Qi$^{3}$}
\authorblockA{$^{1}$Beijing University of Posts and Telecommunications, Beijing, China\\
Email: longai@bupt.edu.cn}
\authorblockA{$^{2}$Baidu Inc., Beijing, China\\
Email: caohuo@baidu.com}
\authorblockA{$^{3}$Tsinghua University, Beijing, China\\
Email: qzy24@mails.tsinghua.edu.cn}
\authorblockA{$^{*}$Corresponding author}}

\maketitle
\thispagestyle{plain}
\pagestyle{plain}

\input{sec0_abstract}
\input{sec1_intro}
\input{sec2_problem}
\input{sec3_method}
\input{sec4_experiments}
\input{sec5_discussion}

\bibliographystyle{plainnat}
\bibliography{refs}

\input{sec6_appendix}

\end{document}

%% file: sec0_abstract.tex
\begin{abstract}
Vision-language-action (VLA) policies fine-tuned to near-perfect success on LIBERO fail when the target object is moved or the instruction names a different object. In MolmoAct2, counterfactual patching recovers a median of 93\% of the scene-induced endpoint change through a narrow text-token channel, yet at the place stage the action-chunk endpoint follows a median 7.5\% of the target displacement: the target information reaches the action expert but has weak control over the generated action. Correcting every action toward the target, however, disrupts skills that were working. We propose \emph{intent-aware selective correction}. A teacher specifies an ordered plan of interaction points, and at each chunk we modify the frozen policy's action only when the interaction point it is heading for differs from the planned one. Intent is estimated from two complementary signals---a linear probe on the action expert, which reveals motion toward a memorized location, and the chunk heading, which reveals motion toward the wrong object---fused by a fixed rule. Our main validation is single pick-and-place on two VLAs. On LIBERO-PRO (three seeds, 200 episodes per condition per seed), fusion raises MolmoAct2 from 22.2\% to 51.0\% under position and from 47.2\% to 69.8\% under task perturbation, at a cost of 1.2 percentage points on unperturbed scenes, and raises $\pi_{0.5}$ from 48.7\% to 67.7\% and from 12.8\% to 49.8\% at a cost of 3.4 points. Beyond pick-and-place, oracle-supervised correction improves position-perturbed success at the suite level on \texttt{libero\_goal} and \texttt{libero\_10}, while the learned long-horizon system remains limited by progress estimation and spatial interaction representations.
\end{abstract}

%% file: sec1_intro.tex
\section{Introduction}
\label{sec:intro}

\begin{figure*}[t]
\centering
\includegraphics[width=\textwidth]{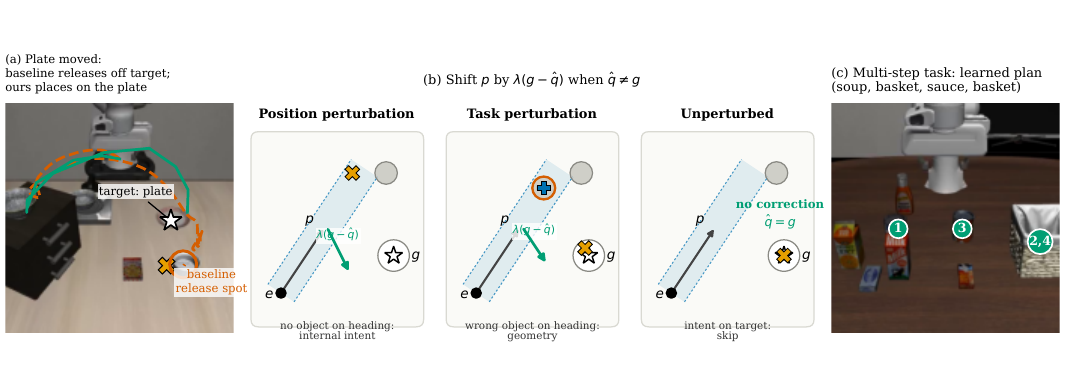}
\caption{(a) Position perturbation: the fine-tuned VLA ignores the moved plate and releases the bowl far from it (dashed); with our correction it places the bowl on the plate (solid). (b) Our correction reads the frozen policy's intended interaction point from two complementary signals and changes the action only when this point differs from the planned one. (c) The same interaction-point formulation describes multi-step tasks; the numbered points are the plan predicted by the learned teacher. Panels (a) and (c) show frames from simulated LIBERO rollouts; (b) is a schematic.}
\label{fig:teaser}
\end{figure*}

Generalist VLA policies such as $\pi_0$~\cite{black2024pi0}, $\pi_{0.5}$~\cite{pi05} and MolmoAct2~\cite{molmoact2} reach 95--99\% success on LIBERO~\cite{liu2023libero} after fine-tuning; the original MolmoAct reports 86.6\%~\cite{lee2025molmoact}. LIBERO-PRO~\cite{libero_pro} and LIBERO-Plus~\cite{libero_plus} show that much of this success does not survive small, task-relevant changes. Suppose the plate is moved (\emph{position perturbation}). A fine-tuned MolmoAct2 then succeeds in 22\% of spatial-suite episodes, and it typically releases the bowl where the plate used to be (\cref{fig:teaser}a). If the instruction instead names a different object already on the table (\emph{task perturbation}), success on the object suite falls to 47\%.

\noindent\textbf{Weak goal-to-action responsiveness.} One might expect the policy simply fails to perceive the change. In MolmoAct2 it does reach the model: replacing the scene with a counterfactual one changes the predicted action, and counterfactual patching recovers a median of 93\% of the scene-induced endpoint change through text-token keys and values of the vision-language model. Yet the place-stage chunk endpoint follows only a small fraction of the target displacement, and strengthening that channel saturates (\cref{sec:diag}). Related evidence that goal information can be present without controlling the action was reported concurrently for other VLAs~\cite{encoded_not_control}. We measure the behavioral gain directly and add an interface dose-response. These findings motivate correcting the generated action directly, rather than relying solely on intermediate target representations.

\noindent\textbf{Unconditional correction disrupts learned skills.} Inference-time steering of diffusion and flow policies is an active area~\cite{itps,vls,interactvla,ups,afi}. A recurring lesson is that steering trades task alignment against distribution shift~\cite{itps}. Turning chunks toward the teacher's target, even behind a distance gate, lowers unperturbed object-suite success from 98.5\% to 55.5\%. The key question is therefore \emph{when} to correct.

\noindent\textbf{Our approach.} We answer this question at the level of \emph{interaction points}: the places where the robot is about to change the scene, such as the object to grasp, the receptacle, a handle, or a knob. A teacher specifies the ordered interaction points of the task. At every chunk we estimate which interaction point the frozen policy is heading for, and we correct only if it differs from the current planned one. The estimate comes from two signals that fail in complementary ways. A probe on the action expert reveals intent toward a memorized location even when the original target location is empty. The chunk's heading reveals motion toward the wrong object, where the internal representation already encodes the instructed target. A fixed rule fuses the two, using geometry when it is unambiguous and the internal intent otherwise.

\noindent\textbf{Hypotheses.} We test four hypotheses.
\hyp{1}: under target perturbations the scene change reaches the frozen VLA, but it has low control gain over the generated action.
\hyp{2}: unconditional correction toward the correct target harms behavior that was already correct.
\hyp{3}: internal intent and action geometry detect different target errors, and fusing them gives a better overall trade-off between perturbed and unperturbed success than either alone.
\hyp{4}: the principle transfers across VLAs and, given correct interaction targets, across interaction types. We find support for \hyp{1} on MolmoAct2, \hyp{2}--\hyp{3}, and cross-VLA transfer; cross-type transfer holds only in part.

\noindent\textbf{Contributions.} (i) A quantitative diagnosis of weak goal-to-action responsiveness in a flow-matching VLA, through counterfactual patching and an interface dose-response. (ii) An intent-aware selective correction framework that combines internal policy representations with action geometry to identify and correct target-level errors without retraining the base policy. (iii) Cross-model evaluation on MolmoAct2 and $\pi_{0.5}$ under target perturbations, together with an exploratory analysis beyond pick-and-place.

\noindent\textbf{Related work.} \emph{Diagnoses.} LIBERO-PRO and LIBERO-Plus show that fine-tuned VLAs under-use layout and language; IGAR~\cite{igar} recalibrates attention toward the instruction, and~\cite{encoded_not_control} reports decodable but non-controlling goals. \emph{Steering frozen policies.} Inference-time methods shape the generation through guidance~\cite{itps,dynaguide,vls,interactvla}, condition the flow on real-time inputs~\cite{flowcontrol}, or learn a cue-conditioned affine transform of the chunk~\cite{cuetheflow}; others steer in latent space~\cite{dsrl}, keep the policy in distribution~\cite{lpb}, or edit internal representations~\cite{roboirs}. Verifiers select among sampled actions~\cite{forewarn,robomonkey,seal}, and UPS decides when to act or ask from verifier uncertainty~\cite{ups}. \emph{Agentic correction.} AFI pairs a GPT-4o agent with memory-trap detection and an affordance field~\cite{afi}; FIT-MAC adds VLM agents with scripted correctors~\cite{fitmac}; SPARK plans over anchored keypoints~\cite{spark}. Unlike guidance that steers every chunk toward a target, and unlike detectors driven by an external agent or verifier score, we decide \emph{whether} to correct from the policy's own intent. We quantify the gap with a counterfactual response analysis, use internal intent rather than an external task score, combine it with action geometry, and correct at the target level without retraining the policy or an adapter.

%% file: sec2_problem.tex
\section{Diagnosing Target Neglect}
\label{sec:diag}

\noindent\textbf{Setting.} A frozen flow-matching VLA $\pi$ maps an observation $o_t$ (images and proprioception) and an instruction $\ell$ to a chunk $a = a_{t:t+H}$ of end-effector deltas. MolmoAct2 integrates a learned velocity $v_\theta(x,\tau\,|\,o_t,\ell)$ from noise at $\tau{=}0$ to actions at $\tau{=}1$ in 8 Euler steps with $H{=}10$; $\pi_{0.5}$ uses 10 steps with the opposite time convention. A target perturbation changes the pose of the instructed target (position) or the identity of the instructed target (task). In both cases all objects come from the same asset set as the demonstrations. We seek an inference-time operator that raises perturbed success without retraining $\pi$.

\begin{figure}[t]
\centering
\includegraphics[width=\columnwidth]{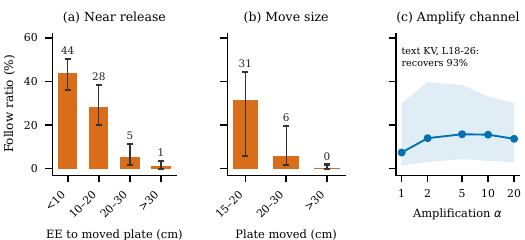}
\caption{Target neglect in MolmoAct2 (spatial suite, plate moved). Place-stage action-chunk endpoints (156 calls, 40 episodes). (a) Follow ratio vs.\ end-effector distance to the moved plate: the chunk endpoint shows limited responsiveness to the target displacement except near release. (b) Follow ratio vs.\ displacement size: the response shrinks for larger moves. (c) Patching through text-token keys/values of VLM layers 18--26 recovers a median of 93\% of the scene-induced endpoint change; amplifying it saturates at a median follow ratio of about 16\% (shaded: interquartile range). Bars in (a,b) are medians; whiskers are interquartile ranges across the 156 place-stage calls pooled in each bin.}
\label{fig:diag}
\end{figure}

\noindent\textbf{Behavioral gain (\hyp{1}).} At each policy call we restore the moved plate to its reference location from the same simulator state and compare the predicted chunk endpoints between the two scenes, using the same flow noise (two fixed seeds, averaged). The follow ratio is $(p_{\text{real}} - p_{cf})\cdot d/\|d\|^2$, with $d$ the plate displacement. It measures one chunk (about 6\,cm of travel), not the final release point, so early transport chunks need not follow fully. Over 40 position-perturbed episodes (156 place-stage calls), the median is 7.5\% (interquartile range 1.5--35\%; \cref{fig:diag}a). The grasp endpoint, a control, has a median of 1.4\%. Chunks within 10\,cm of the moved plate, where the endpoint should follow, have a median of 44\%, and the last place chunk of each episode 37\%. The ratio also falls with the size of the move (median 29\% for 15--25\,cm, 2.7\% above 25\,cm). This is not only an artifact of dividing by $\|d\|$: the absolute endpoint shift itself decreases with $\|d\|$ (Spearman $\rho{=}{-}0.40$).

\noindent\textbf{Interface dose-response.} We run the action expert on the real scene but take the keys/values of one layer group and token segment from the counterfactual pass. The \emph{recovered fraction} is the projection of the resulting endpoint change onto the full counterfactual change, $(p_v - p_{\text{real}})\cdot(p_{cf} - p_{\text{real}})/\|p_{cf} - p_{\text{real}}\|^2$. Counterfactual patching through text tokens of VLM layers 18--26 recovers a median of 93\% of this scene-induced endpoint change (94\% excluding calls whose full change is below 1\,cm), and 8\% of the same change through image tokens over all layers. Writing $\mathrm{KV}_{cf} + \alpha(\mathrm{KV} - \mathrm{KV}_{cf})$ into this channel raises the median follow ratio from 7\% at $\alpha{=}1$ to 16\% at $\alpha{=}5$, and it does not rise further up to $\alpha{=}20$ (\cref{fig:diag}c). The scene change therefore reaches the action expert through a narrow channel, but scaling that channel does not make the action follow the target fully.

Exploratory interventions on intermediate representations (activation editing, target injection into the initial noise or early flow steps, and training-side geometry changes) did not meaningfully raise position-perturbed success (at most 24.5\% vs.\ 22.2\%). In the original LIBERO demonstrations the plate varies by only 0.9\,cm, consistent with reliance on demonstrated motion patterns. This motivates correcting the generated action selectively.

%% file: sec3_method.tex
\section{Intent-Aware Interaction-Point Correction}
\label{sec:method}

\subsection{Interaction-point formulation}
An \emph{interaction point} is the end-effector position at the moment a scene degree of freedom starts to change: a free object starts to move with the gripper, a drawer or knob joint starts to turn, or the gripper releases an object. A task is described by an ordered plan $\mathcal{P} = (g_1,\dots,g_N)$ of interaction points in the table plane and a progress index $s_t \in \{1,\dots,N\}$. At every chunk the method computes
\begin{equation}
a' = \mathcal{C}\big(a,\ \hat q_t,\ g_{s_t}\big),
\end{equation}
where $a$ is the chunk proposed by the frozen policy, $\hat q_t$ is the interaction point the policy is heading for, and $\mathcal{C}$ returns $a$ unchanged when $\hat q_t$ and $g_{s_t}$ designate the same interaction. The teacher predicts the plan $\mathcal{P}$ once per episode; progress $s_t$ selects the pending target $g_{s_t}$; intent $\hat q_t$ is estimated at every chunk from the probe and the chunk heading, fused by a fixed rule; and $\mathcal{C}$ compares $\hat q_t$ with $g_{s_t}$ and edits the chunk only when they designate different interactions. Pick-and-place is the instance $N{=}2$ (object, receptacle), our main evaluation. Drawer, knob, push, and multi-step tasks fit the same formulation with longer plans (\cref{fig:teaser}c) and characterize its limits.

\subsection{Complementary policy-intent estimation}
\noindent\textbf{Chunk endpoint.} At the first flow step the clean estimate of the chunk is $\hat x = x + (1-\tau)\,v$ for MolmoAct2 and $\hat x = x - \tau v$ for $\pi_{0.5}$. Let $D(\cdot)$ map a normalized chunk to physical controller deltas. A $3{\times}3$ linear map $K$, fit by least squares on 1109 chunks of unmodified rollouts in training layouts and shared by both policies, converts the summed translation of the executed steps into end-effector displacement; its residual is 1.4\,cm against a 9.1\,cm RMS displacement. This gives the predicted endpoint $p = e + K\,\mathrm{sum}(D(\hat x)) \in \mathbb{R}^3$, where $e$ is the current end-effector position. A bar denotes the table-plane part, e.g.\ $\bar p, \bar e \in \mathbb{R}^2$; interaction points, targets, and intent estimates are table-plane points.

\noindent\textbf{Internal intent.} This \emph{policy-intent probe} is labeled with where the policy itself interacts next in its own rollouts, not with where the target is. We pool action-expert activations from several blocks at the first flow step and append $e$. One ridge head per stage regresses the next interaction point $\hat q_{\mathrm{int}}$. Labels are read from simulator state at training time only, are never used at inference, and are object-level regression targets, not true end-effector contact points: the grasp label is the initial position of the object the policy actually grasped, and the place label is the position of the candidate object nearest the grasped object's final resting point, a spatial proxy for the release location. The heads are fit on 1089 rollouts of the unmodified policy in randomized layouts of the \emph{training} suites. For pick-and-place, a logistic head on the same features predicts the stage (grasp or place; held-out accuracy 0.93). Median held-out errors are 4.4\,cm (grasp) and 8.9\,cm (place), against 6.1 and 11.2\,cm for the current end-effector position (lead-time analysis in \cref{app:diag}).

\noindent\textbf{Geometric intent.} The chunk heading $u = (\bar p - \bar e)/\|\bar p - \bar e\|$ defines a ray in the table plane. The geometric intent $\hat q_{\mathrm{geo}}$ is the \emph{unique} object candidate ahead on this ray within $\sigma{=}6$\,cm of it. If the arm is nearly static, it is the candidate within $\sigma$ of $\bar p$. Otherwise $\hat q_{\mathrm{geo}}$ is undefined. Candidates are SAM~\cite{sam} masks of the first agent-view frame, computed once per episode and lifted to 3-D centroids with depth; each candidate also has a footprint radius estimated from the spread of its mask.

\noindent\textbf{Fusion.} When the heading identifies a unique object, geometric intent directly indicates the policy's impending motion, even when its internal representation points to the instructed target; when no unique candidate exists, the probe provides a complementary estimate, including intent toward memorized empty locations. The gate is fixed: $\hat q = \hat q_{\mathrm{geo}}$ if it is defined, and $\hat q = \hat q_{\mathrm{int}}$ otherwise, where $\hat q_{\mathrm{int}}$ is the running mean over the current stage, reset at stage changes. Which signal is used therefore varies per chunk with the current action and candidates.

\subsection{Target specification and progress tracking}
A shared pointing teacher for both policies, MolmoAct2 adapted with LoRA on randomized layouts of the training suites, predicts the plan once per episode. Its pixel points are lifted to 3-D, and object points snap to the nearest candidate. For pick-and-place, progress comes from the internal stage head. For general plans, $s_t$ advances on detected interaction events: grasping the current object, releasing it, or engaging and then leaving a fixture. These events are proxies, not proof of success. As a diagnostic reference, an oracle teacher reads the plan and the progress index from the simulator's goal predicates. With oracle progress, a displaced object also triggers a privileged re-grasp, so oracle progress affects both progress estimation and recovery (\cref{app:results}).

\subsection{Selective correction operator}
Both $\hat q$ and $g = g_{s_t}$ are snapped to the nearest candidate within $\sigma$. $\mathcal{C}$ returns $a$ if both reach the same candidate, or if the snapped intent falls inside the target's footprint radius. Fixtures are not candidates; for them a distance test between $\hat q$ and $g$ plays the same role. Otherwise the desired table-plane endpoint is $p^\star = \bar p + \lambda (g - \hat q)$, where $\lambda = \mathrm{clip}\big(\langle \bar p-\bar e,\, \hat q-\bar e\rangle / (\|\hat q-\bar e\|^2+10^{-9}),\ 0,\ 1\big)$ is the fraction of the way the chunk travels toward $\hat q$; $p^\star$ is computed at the first flow step and held fixed during integration. General plans add one rule: when the probe indicates no further interaction while a step is still pending, the endpoint is moved toward $g$ by a bounded amount. It is not used for pick-and-place. We use two implementations of $\mathcal{C}$:
\begin{itemize}
\item \emph{In-flow}, used for all main results. At every flow step, $p_\tau$ is the endpoint computed as above from the current clean estimate, $\hat x_\tau{=}x_\tau{+}(1{-}\tau)v_\tau$ for MolmoAct2 ($\tau$: $0{\to}1$, $\Delta\tau{=}1/8$) and $\hat x_\tau{=}x_\tau{-}\tau v_\tau$ for $\pi_{0.5}$ ($\tau$: $1{\to}0$), and $\bar p_\tau$ is its table-plane part. The update is
\begin{equation}
\begin{aligned}
\text{MolmoAct2:}\;& v_\tau \leftarrow v_\tau + \frac{\beta\,K_{\parallel}^{-1}(p^\star-\bar p_\tau)}{H\,s\,\max(1-\tau,\Delta\tau)},\\
\pi_{0.5}:\;& v_\tau \leftarrow v_\tau - \frac{\beta\,K_{\parallel}^{-1}(p^\star-\bar p_\tau)}{H\,s\,\max(\tau,10^{-2})},
\end{aligned}
\end{equation}
where $K_{\parallel}$ is the $2{\times}2$ table-plane block of $K$, $s$ the per-axis scale of $D$ (the half-range of the action normalization for MolmoAct2, the standard deviation for $\pi_{0.5}$) applied elementwise, $H{=}10$ the number of executed steps, and $\beta{=}0.5$. The correction is broadcast over the $H$ executed steps ($\pi_{0.5}$ predicts 50 steps and executes the first 10, so $D$, the sum, and the correction cover only those) and changes only the two table-plane dimensions; height, rotation, and gripper commands are untouched.
\item \emph{Post hoc.} After integration, the chunk is translated so that its table-plane endpoint moves by $\gamma (p^\star - \bar p)$.
\end{itemize}
With matched magnitude ($\gamma{=}0.65$, the gap fraction the in-flow version closes in practice), the post hoc version reaches similar success rates in a single-seed ablation (\cref{sec:exp}). Only the policy-specific readout heads are re-fit: for $\pi_{0.5}$ both the stage head and the intent heads are retrained on its action expert (1120 rollouts; held-out grasp and place errors 4.6 and 8.5\,cm), while the pointing teacher, the geometric fusion rule, and the correction operator are shared. The policy weights stay frozen, but the pointing LoRA and these heads are fit offline on training-suite rollouts.

%% file: sec4_experiments.tex
\section{Experiments}
\label{sec:exp}

\noindent\textbf{Setup.} We use MolmoAct2~\cite{molmoact2} fully fine-tuned on LIBERO (40k steps) and the public LIBERO-fine-tuned $\pi_{0.5}$~\cite{pi05}, both frozen. Evaluation uses the official LIBERO-PRO suites: \emph{position} is \texttt{libero\_spatial\_swap} and \emph{task} is \texttt{libero\_object\_task}. For the task suite, the perturbed instruction is actually fed to the policy, which fixes a harness bug that passed the original instruction. Unperturbed spatial and object suites are controls. Each cell has 10 tasks $\times$ 20 episodes $=$ 200 episodes; all results, baselines included, use this same fixed harness. We report mean $\pm$ sample standard deviation over seeds 1000/1001/1002 where marked, and seed 1000 otherwise. Probes, teachers and $K$ are fit only on randomized layouts of the training suites, and thresholds come from those layouts or from the single-signal variants. The fusion rule was developed from single-signal ablations on seed 1000 of the position and task perturbation suites. After fixing the rule and thresholds, we evaluated it on seeds 1001/1002 (seed robustness) and on $\pi_{0.5}$ (cross-model transfer, with only its readout heads refit), and tested it on object-swap, an additional perturbation suite in the same benchmark, without further tuning.

\begin{figure*}[t]
\centering
\includegraphics[width=0.92\textwidth]{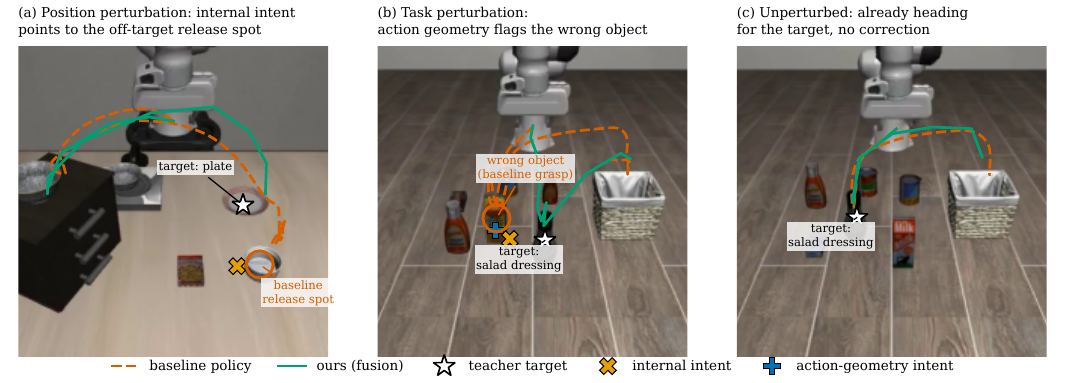}
\caption{Representative MolmoAct2 rollouts (seed 1000), with the baseline (dashed) and fusion (solid); initial object positions are identical across pairs. Markers show intent estimates at the first correction in the agent-view camera. (a) Plate moved: no unique object lies on the chunk heading; the internal intent points 5\,cm from where the baseline releases the bowl, 25\,cm from the plate. (b) Instruction asks for the salad dressing: the baseline grasps the orange juice carton, which the geometric intent identifies. (c) Unperturbed: the policy heads for the target and no correction is applied.}
\label{fig:cases}
\end{figure*}

\begin{table}[t]
\centering
\caption{Main results: success (\%), mean $\pm$ sample std over seeds 1000/1001/1002, 200 episodes per condition per seed. All rows use the same fixed harness. Per-seed values are in \cref{tab:seeds}.}
\label{tab:main}
\setlength{\tabcolsep}{3.0pt}
\begin{tabular}{llcccc}
\toprule
 & & \multicolumn{2}{c}{Perturbed} & \multicolumn{2}{c}{Unperturbed} \\
\cmidrule(lr){3-4}\cmidrule(lr){5-6}
Policy & Method & Position & Task & Spatial & Object \\
\midrule
\multirow{3}{*}{MolmoAct2} & none & 22.2{\scriptsize$\pm$1.3} & 47.2{\scriptsize$\pm$1.2} & 96.5{\scriptsize$\pm$1.3} & 98.5{\scriptsize$\pm$0.5} \\
 & internal intent & \textbf{54.8}{\scriptsize$\pm$4.5} & 63.0{\scriptsize$\pm$1.3} & 93.3{\scriptsize$\pm$0.3} & 89.2{\scriptsize$\pm$2.5} \\
 & fusion (ours) & 51.0{\scriptsize$\pm$1.5} & \textbf{69.8}{\scriptsize$\pm$1.0} & 95.7{\scriptsize$\pm$1.3} & 97.0{\scriptsize$\pm$0.9} \\
\midrule
\multirow{2}{*}{$\pi_{0.5}$} & none & 48.7{\scriptsize$\pm$1.8} & 12.8{\scriptsize$\pm$0.3} & 96.2{\scriptsize$\pm$1.5} & 99.3{\scriptsize$\pm$0.3} \\
 & fusion (ours) & \textbf{67.7}{\scriptsize$\pm$1.8} & \textbf{49.8}{\scriptsize$\pm$0.6} & 93.3{\scriptsize$\pm$1.6} & 95.3{\scriptsize$\pm$0.3} \\
\bottomrule
\end{tabular}
\end{table}

\noindent\textbf{Main results.} On MolmoAct2, fusion adds 28.8 points under position perturbation and 22.7 under task perturbation, 25.8 on average (\cref{tab:main}). The unperturbed average drops by 1.2 points. Internal intent alone gives the best position result but costs 6.3 points unperturbed, and geometry removes most of that cost while improving the task axis. On \texttt{libero\_object\_swap}, which was not used to design the rule, fusion raises MolmoAct2 from 51.3 to 74.5\% and $\pi_{0.5}$ from 19.8 to 54.0\%, both over three seeds (\cref{tab:heldout}).

\begin{table}[t]
\centering
\caption{Ablations on MolmoAct2 (seed 1000, success \%). ``Net'' is the mean gain on the two perturbed suites minus the mean loss on the two unperturbed suites, relative to A; we define it here as a summary, after the runs. ``Corr.'' is the fraction of chunks corrected on unperturbed object scenes. Single seed; seed-to-seed standard deviations in \cref{tab:main} reach 4.5 points.}
\label{tab:abl}
\setlength{\tabcolsep}{2.2pt}
\begin{tabular}{lcccccc}
\toprule
Variant & Pos. & Task & Sp. & Obj. & Net & Corr. \\
\midrule
A\ \ no correction & 21.0 & 48.5 & 95.0 & 98.5 & 0.0 & 0\% \\
B\ \ steer toward teacher target & 21.0 & 41.5 & 72.5 & 46.5 & $-$40.8 & 100\% \\
B2\ + 6\,cm distance gate & 37.0 & 43.5 & 90.0 & 55.5 & $-$18.5 & 70\% \\
B3a\ action-geometry intent & 30.5 & 68.5 & 96.5 & 97.5 & 15.0 & 17\% \\
B3b\ B3a + gripper-state stage & 32.5 & 41.5 & 95.5 & 60.0 & $-$16.8 & -- \\
C\ \ internal intent & \textbf{54.5} & 62.0 & 93.5 & 92.0 & 19.5 & 37\% \\
D\ \ C, post hoc, full shift & 39.5 & \textbf{70.0} & 85.5 & 83.0 & 7.5 & -- \\
D2\ C, post hoc, $\gamma{=}0.65$ & \textbf{55.5} & 60.0 & 93.5 & 88.0 & 17.0 & -- \\
Fusion (ours) & 51.0 & 69.0 & \textbf{97.0} & \textbf{98.0} & \textbf{26.0} & 20\% \\
\bottomrule
\end{tabular}
\end{table}

\begin{figure}[t]
\centering
\includegraphics[width=\columnwidth]{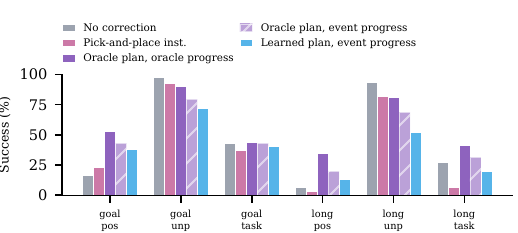}
\caption{Beyond pick-and-place (MolmoAct2): decomposition of the general instance on \texttt{libero\_goal} and \texttt{libero\_10}. Three seeds (1000--1002) unless noted: the pick-and-place row is seed 1000, and the task columns of the two oracle rows are seed 1000. With oracle plan and progress, position success rises by 36.5 (goal) and 28.0 (long) points.}
\label{fig:generic}
\end{figure}

\noindent\textbf{Why selective correction? (\hyp{2})} B and B2 are naive-correction baselines. Steering every chunk toward the teacher target (B) leaves position at 21.0\% and drops unperturbed object success to 46.5\%. Adding a 6\,cm gate (B2) still corrects 70\% of unperturbed chunks and leaves object success at 55.5\%.

\noindent\textbf{Why two intent signals? (\hyp{3})} B3a keeps every component of C and replaces only the internal intended point with the geometric one. It loses 24 points on position (30.5 vs.\ 54.5). Under position perturbation the arm heads toward the memorized location, and 14\% of chunks have no candidate on their heading (\cref{fig:cases}a). It gains 6.5 points on task (68.5 vs.\ 62.0): the internal read-out often already reports the instructed object, while the heading reveals the wrong pick (\cref{fig:cases}b). Replacing the internal stage head with gripper state (B3b) drops task to 41.5\% and unperturbed object to 60.0\%. Fusion takes geometry in 42--60\% of chunks and corrects 20\% of unperturbed chunks; in 63\% of its geometry-sourced grasp-stage corrections on the task suite the geometric intent lies within 5\,cm of a specific non-target object. It has the highest net score, also over three seeds (24.6 vs.\ 18.0 for C).

\noindent\textbf{Where to apply the correction.} D overshoots; scaled to the matched gap, D2 matches C (single seed).

\noindent\textbf{Across models (\hyp{4}).} The same pipeline, with only the policy-specific readout heads re-fit, adds 19.0 and 37.0 points to $\pi_{0.5}$ (28.0 on average) at a cost of 3.4 percentage points unperturbed (\cref{tab:main}). On the same policy under their own protocols, VLS~\cite{vls} reports 41.0$\to$42.0 (position) and 10.5$\to$41.0 (task), AFI~\cite{afi} $+21.7$ on position, and FIT-MAC~\cite{fitmac} 20.0$\to$37.0 (position) and 1.0$\to$80.0 (task); harnesses and episode counts differ. Fusion takes 0.69--0.70\,s per chunk, compared with 0.69\,s for eager baseline inference and 0.23\,s with CUDA graphs, which are disabled in our implementation; episode reset grows from 3.1\,s to 6.3\,s for the teacher query and the SAM pass.

\noindent\textbf{Across interaction types (\hyp{4}).} On \texttt{libero\_goal} and \texttt{libero\_10} (baselines over three seeds: position/unperturbed 16.8/97.3\% and 7.0/93.3\%), the pick-and-place instance hurts long-horizon task success (27.5\%$\to$7.0\% on seed 1000). \Cref{fig:generic} decomposes the general instance (full table in \cref{tab:general}). Over three seeds, oracle plan and progress reach $53.3$\% (goal) and $35.0$\% (long) under position perturbation, but unperturbed success drops to $90.2$\% and $80.7$\%. Event-based progress lowers unperturbed long-horizon success to $68.8$\% and the learned plan lowers it further; oracle progress also enables the privileged re-grasp, so that step changes both progress and recovery. The learned system gains $+21.4$ (goal) and $+6.5$ (long) points under position perturbation, but unperturbed success falls to $72.0\pm2.6$\% and $52.0\pm1.3$\%, task perturbation decreases on both suites ($40.7$ vs.\ 43.0\% and $19.5$ vs.\ 27.3\%), and its pick-and-place cells ($47.5/65.2/93.2/85.0$) trail the pick-and-place instance.

%% file: sec5_discussion.tex
\section{Discussion and Limitations}
\label{sec:disc}

\hyp{1}--\hyp{3} and transfer across VLAs are supported; transfer across interaction types holds only in part. The correction acts in the table plane, so descent failures remain. On long-horizon tasks, the learned system is limited by progress estimation and by the interaction-point representation: even with oracle plans and progress, unperturbed long-horizon success stays 12.7 points below the baseline (three seeds), suggesting that interaction-point representations alone are insufficient for some complex tasks. The diagnosis covers MolmoAct2 only, and all experiments are in simulation.

%% file: sec6_appendix.tex
\appendices

\section{Additional experimental results}
\label{app:results}

\begin{table}[H]
\centering
\caption{Per-seed success (\%) behind \cref{tab:main}. Columns: position, task, spatial unperturbed, object unperturbed.}
\label{tab:seeds}
\setlength{\tabcolsep}{4pt}
\begin{tabular}{llcccc}
\toprule
Policy & Method & Seed & Pos. & Task & Sp. \ / \ Obj. \\
\midrule
\multirow{9}{*}{MolmoAct2} & \multirow{3}{*}{none} & 1000 & 21.0 & 48.5 & 95.0 / 98.5 \\
 & & 1001 & 22.0 & 46.5 & 97.0 / 99.0 \\
 & & 1002 & 23.5 & 46.5 & 97.5 / 98.0 \\
\cmidrule(lr){2-6}
 & \multirow{3}{*}{internal} & 1000 & 54.5 & 62.0 & 93.5 / 92.0 \\
 & & 1001 & 50.5 & 64.5 & 93.0 / 87.5 \\
 & & 1002 & 59.5 & 62.5 & 93.5 / 88.0 \\
\cmidrule(lr){2-6}
 & \multirow{3}{*}{fusion} & 1000 & 51.0 & 69.0 & 97.0 / 98.0 \\
 & & 1001 & 49.5 & 69.5 & 95.5 / 96.5 \\
 & & 1002 & 52.5 & 71.0 & 94.5 / 96.5 \\
\midrule
\multirow{6}{*}{$\pi_{0.5}$} & \multirow{3}{*}{none} & 1000 & 50.5 & 13.0 & 97.5 / 99.0 \\
 & & 1001 & 47.0 & 13.0 & 94.5 / 99.5 \\
 & & 1002 & 48.5 & 12.5 & 96.5 / 99.5 \\
\cmidrule(lr){2-6}
 & \multirow{3}{*}{fusion} & 1000 & 66.0 & 49.5 & 94.5 / 95.5 \\
 & & 1001 & 69.5 & 49.5 & 91.5 / 95.5 \\
 & & 1002 & 67.5 & 50.5 & 94.0 / 95.0 \\
\bottomrule
\end{tabular}
\end{table}

\begin{table}[H]
\centering
\caption{Object-swap suite \texttt{libero\_object\_swap}, per seed. The fusion rule was fixed before any run on this suite, and $\pi_{0.5}$ had never been run on it.}
\label{tab:heldout}
\begin{tabular}{llcc}
\toprule
Policy & Method & Per seed & Mean \\
\midrule
\multirow{2}{*}{MolmoAct2} & none & 53.5 / 48.0 / 52.5 & 51.3 \\
 & fusion & 75.0 / 75.0 / 73.5 & \textbf{74.5} \\
\midrule
\multirow{2}{*}{$\pi_{0.5}$} & none & 20.0 / 20.0 / 19.5 & 19.8 \\
 & fusion & 49.5 / 57.0 / 55.5 & \textbf{54.0} \\
\bottomrule
\end{tabular}
\end{table}

\begin{table}[H]
\centering
\caption{General instance on \texttt{libero\_goal} and \texttt{libero\_10} (MolmoAct2). Three seeds (1000--1002) unless noted: the pick-and-place row is seed 1000, and the task columns of the two oracle rows are seed 1000.}
\label{tab:general}
\setlength{\tabcolsep}{2.6pt}
\begin{tabular}{lcccccc}
\toprule
 & \multicolumn{3}{c}{goal} & \multicolumn{3}{c}{long} \\
\cmidrule(lr){2-4}\cmidrule(lr){5-7}
Configuration & Pos. & Unp. & Task & Pos. & Unp. & Task \\
\midrule
No correction (3 seeds) & 16.8 & 97.3 & 43.0 & 7.0 & 93.3 & 27.3 \\
Pick-and-place instance & 23.0 & 93.0 & 37.5 & 3.0 & 82.0 & 7.0 \\
Oracle plan + oracle progress (3) & 53.3 & 90.2 & 44.0 & 35.0 & 80.7 & 41.0 \\
Oracle plan + event progress (3) & 43.0 & 79.2 & 43.0 & 19.5 & 68.8 & 31.5 \\
Learned plan + event progress (3) & 38.2 & 72.0 & 40.7 & 13.5 & 52.0 & 19.5 \\
\bottomrule
\end{tabular}
\end{table}

\noindent\textbf{Oracle configurations.} The oracle teacher reads the plan and, in the first oracle row, the progress index from the simulator's goal predicates. Oracle progress also enables a privileged re-grasp when the current object has been displaced, so the step from the first to the second oracle row changes both progress estimation and recovery. Per-seed values for the three-seed rows: oracle plan + oracle progress, goal position 53.5 / 51.5 / 55.0 and unperturbed 89.0 / 90.5 / 91.0, long position 36.5 / 36.0 / 32.5 and unperturbed 82.5 / 82.5 / 77.0; oracle plan + event progress, goal 41.0 / 43.0 / 45.0 and 79.5 / 81.5 / 76.5, long 18.0 / 16.5 / 24.0 and 69.5 / 68.5 / 68.5.

\section{Additional diagnostic results}
\label{app:diag}

All numbers below come from the same 40 position-perturbed episodes of MolmoAct2 (156 place-stage and 603 grasp-stage calls). In 5 of the 40 episodes the policy never lifts the bowl, so they contribute no place-stage call; the last-chunk row therefore has 35 entries. Real and counterfactual passes share the flow noise: two fixed seeds per call, averaged. Calls within an episode are not independent, so we report medians and interquartile ranges rather than confidence intervals, and correlation coefficients only as descriptive statistics.

\begin{table}[H]
\centering
\caption{Place-stage follow ratio (\%), median with interquartile range.}
\label{tab:follow}
\begin{tabular}{lcc}
\toprule
Subset & $n$ & Follow ratio \\
\midrule
All place-stage calls & 156 & 7.5 \ (1.5--35) \\
Grasp stage (control) & 603 & 1.4 \ ($-$0.5--7.2) \\
\midrule
End effector $<$10\,cm from moved plate & 36 & 44.1 \ (36.1--50.5) \\
\quad 10--20\,cm & 32 & 28.2 \ (19.9--38.3) \\
\quad 20--30\,cm & 39 & 5.4 \ (1.7--11.4) \\
\quad $>$30\,cm & 49 & 1.0 \ ($-$0.3--3.4) \\
\midrule
Plate displaced 15--20\,cm & 72 & 31.3 \ (5.7--44.6) \\
\quad 20--30\,cm & 59 & 5.6 \ (1.8--19.6) \\
\quad $>$30\,cm & 25 & 0.3 \ ($-$0.4--1.9) \\
\midrule
Last place chunk per episode & 35 & 36.8 \ (7.2--47.2) \\
\bottomrule
\end{tabular}
\end{table}

The absolute endpoint shift along $d$ also decreases with $\|d\|$ (Spearman $\rho{=}{-}0.40$), so the trend is not only an artifact of dividing by $\|d\|$; permuting $\|d\|$ against a fixed shift gives $\rho{=}{-}0.19$.

\begin{table}[H]
\centering
\caption{Recovered fraction of the counterfactual endpoint change when the keys/values of one layer group and token segment are taken from the counterfactual pass (place stage, median).}
\label{tab:patch}
\begin{tabular}{lcc}
\toprule
Layer group & Image tokens & Text tokens \\
\midrule
VLM 0--8 & 0.000 & $-$0.000 \\
VLM 9--17 & 0.004 & 0.000 \\
VLM 18--26 & 0.010 & \textbf{0.933} \\
VLM 27--35 & 0.059 & 0.008 \\
All layers & 0.084 & 0.948 \\
\bottomrule
\end{tabular}
\end{table}

\noindent\textbf{Dose-response.} Restricting to calls whose full counterfactual change exceeds 1\,cm leaves the 18--26 text share at 0.943 ($n{=}102$), so the ratio is not inflated by small denominators. Amplifying that channel with $\mathrm{KV}_{cf}+\alpha(\mathrm{KV}-\mathrm{KV}_{cf})$ gives median follow ratios of 7.4, 14.0, 15.8, 15.6 and 13.7\% at $\alpha=1,2,5,10,20$.

\noindent\textbf{Probe accuracy and lead time.} On held-out episodes of the training suites, the intent probe reads the grasp point to 4.4\,cm and the place point to 8.9\,cm, against 6.1 and 11.2\,cm for the trivial predictor that returns the current end-effector position. Five to ten chunks before the grasp event, when the arm is still 13.2\,cm from the target, the error is 5.4\,cm; more than ten chunks ahead it is 7.2\,cm. The place point has a smaller margin: 9.1\,cm at 5--10 chunks ahead.